%% file: main.tex
\documentclass[10pt,twocolumn,letterpaper]{article}

\usepackage[pagenumbers]{cvpr} 

\input{preamble}
\usepackage{booktabs}
\usepackage{graphicx}
\usepackage{amsmath}
\usepackage{pgfplots}
\pgfplotsset{compat=1.17}

\definecolor{cvprblue}{rgb}{0.21,0.49,0.74}
\usepackage[pagebackref,breaklinks,colorlinks,allcolors=cvprblue]{hyperref}

\def\confName{CVPR}
\def\confYear{2027}

\title{WorldZero: Mastering Camera Control from Its Own Dreams}

\author{
Pinze Ren$^{1}$ \quad
Linghao Meng$^{2}$ \quad
Junyuan Mao$^{2}$ \quad
Moayad Aloqaily$^{3}$ \quad
Feng He$^{4}$ \quad
Qiankun Li$^{5\dagger}$\\[4pt]
{\normalsize $^{1}$Tsinghua University \quad $^{2}$National University of Singapore \quad $^{3}$United Arab Emirates University}\\
{\normalsize $^{4}$University of Science and Technology of China \quad $^{5}$Nanyang Technological University}\\[2pt]
{\small $^{\dagger}$Corresponding author}
}

\begin{document}
\maketitle
\input{sec/0_abstract_revised}
\input{sec/1_intro_teaser}
\input{sec/2_related_restructured}
\input{sec/3_method_flow}
\input{sec/4_experiments_restructured}
\input{sec/5_conclusion_limitations}

{
    \small
    \bibliographystyle{ieeenat_fullname_unsorted}
    \bibliography{main}
}

\clearpage
\maketitlesupplementary
\appendix
\crefalias{section}{appendix}
\crefname{appendix}{Appendix}{Appendices}
\Crefname{appendix}{Appendix}{Appendices}
\renewcommand{\dblfloatpagefraction}{0.8} 
\input{sec/S_supp}

\end{document}

%% file: preamble.tex
\usepackage{cuted} 

\usepackage{currfile} 

\usepackage{caption} 

\usepackage{microtype}

\renewcommand{\paragraph}[1]{\vspace{.5em}\noindent\textbf{#1}}

\usepackage{pifont}

%% file: sec/0_abstract_revised.tex
\begin{abstract}
Accurate camera control is difficult in autoregressive video world models because small motion errors can accumulate across generated blocks. Supervised correction requires videos paired with reliable camera poses. We present \texttt{WorldZero}, which constructs supervision for post-training from the model's own rollouts. In each round, we estimate camera motion and depth, then reproject generated frames to target poses and supervise the regions supported by the warp. Our \textbf{curriculum with two stages} first uses corrected histories and absolute pose targets to reduce the initial rotation deficit. When an update fails to improve camera control, the next stage learns from recorded rollout histories and defines targets relative to the poses already reached. Color matching and a frequency-based detail constraint support visual quality during training. Across $60$ held-out prompts, mean rotation error on the $44$ prompts with rotation falls from $11.99^\circ$ to $4.13^\circ$, and return orientation error on the $52$ prompts with a return leg falls from $12.73^\circ$ to $4.78^\circ$. \texttt{WorldZero} significantly outperforms the six evaluated baselines using the same backbone and records the lowest mean rotation and return orientation errors among evaluated models without 3D reconstruction at inference. It preserves imaging quality and keeps the base model's inference and runtime.
\end{abstract}

%% file: sec/1_intro_teaser.tex
\section{Introduction}
\label{sec:intro}

\begin{figure}[t]
\centering
\includegraphics[width=\linewidth]{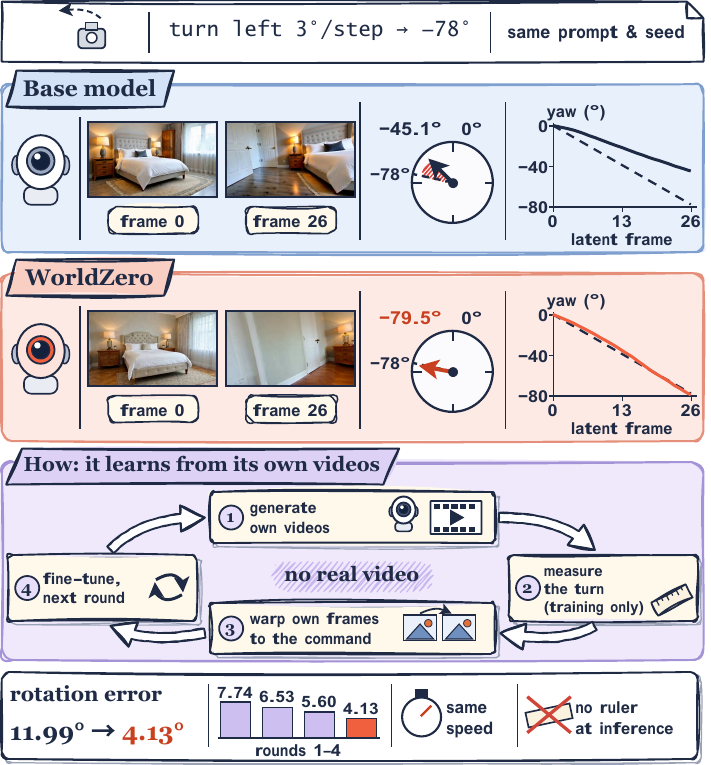}
\caption{\textbf{\texttt{WorldZero} learns more accurate camera control from its own videos.} \textbf{Top.} With the same prompt, seed, and $-78^\circ$ yaw command, \texttt{minWM} reaches $-45.1^\circ$ and \texttt{WorldZero} reaches $-79.5^\circ$ at latent frame~$26$. This example shows the median improvement among prompts with pure yaw rotation. \textbf{Middle.} In each training round, we estimate camera motion and depth from the model's own rollouts and reproject visible regions to construct supervision at target poses. \textbf{Bottom.} Over four accepted rounds, mean rotation error on the $44$ prompts with rotation falls from $11.99^\circ$ to $4.13^\circ$, with unchanged inference time.}
\label{fig:teaser}
\end{figure}

Recent progress in video world models has enabled users to synthesize dynamic scenes and steer virtual cameras through them~\cite{he2025matrix,xu2026ucm,zhao2026minwm}.
This capability offers opportunities for virtual cinematography, visual simulation for robotics, and interactive game environments~\cite{bruce2024genie,valevski2025diffusion}.
Conditioned on text descriptions and camera poses, autoregressive models generate successive video blocks in response to the requested motion~\cite{zhao2026minwm}.

Despite this progress, the autoregressive model we study still exhibits systematic errors in executing camera commands.
When instructed to turn $3^\circ$ per step, our base model \texttt{minWM}~\cite{zhao2026minwm} turns only about $2^\circ$ per step (\cref{fig:teaser}). The discrepancy can accumulate and leave the camera facing the wrong direction after a turn and return.
Learning reliable camera control requires a consistent correspondence between the motion specified by the conditioning signal and the motion represented in the training videos. In the base model's training data, however, the rotation labels command $3^\circ$ per step while the footage turns only about $2^\circ$, matching the under-rotation we observe.
Supervised approaches train with videos paired with camera poses~\cite{he2025cameractrl,bahmani2025ac3d}. Obtaining real videos with accurate, dense camera annotations is costly, limiting the supervision available for correcting this execution gap.
We ask \textit{whether a world model can improve camera control without additional real videos with camera annotations}.

To address this question, we present \texttt{WorldZero}, a framework for recursive self-improvement that learns camera control from video supervision constructed from the model's own rollouts.
Inspired by the iterative generation and improvement used in self-play~\cite{silver2017mastering}, our key insight is that \textbf{the world model can generate its own training experiences, while geometric estimators provide measurements for correcting them}.
We estimate camera motion and depth in these rollouts~\cite{keetha2026mapanything,lin2026depth}, then reproject generated views to the targets defined for each stage, obtaining geometric supervision within the regions supported by the source views.
Inference keeps the base model's procedure, with no geometric estimation or 3D reconstruction during generation.

\begin{figure*}[t]
\centering
\includegraphics[width=\linewidth]{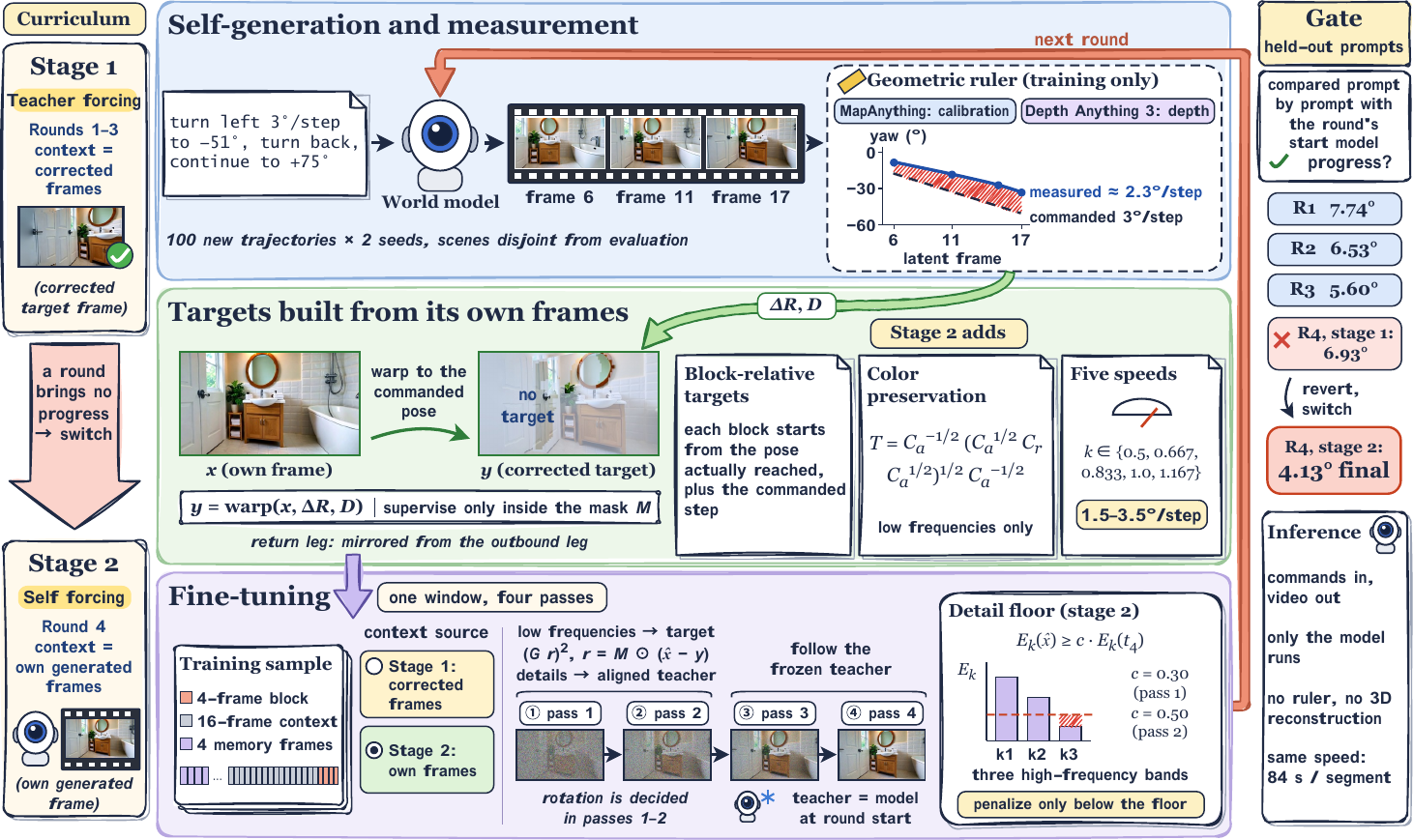}
\caption{\textbf{\texttt{WorldZero} training and inference.} \textbf{(Left)} \emph{Stage~$1$} pairs corrected histories with absolute commanded targets. \emph{Stage~$2$} pairs recorded histories with targets relative to the pose reached. \textbf{(Center)} Reprojection supplies supervision inside the valid mask $M$. The detail floor uses the band energies $E_k$ defined in \cref{eq:worldzero-stage2-loss}. \textbf{(Right)} A held-out comparison guides checkpoint selection.}
\label{fig:method}
\end{figure*}

Learning from corrected videos requires accounting for \emph{exposure bias}, the difference between conditioning on corrected histories during training and generated histories during autoregressive inference~\cite{bengio2015scheduled}.
\texttt{WorldZero} addresses this difference through a \textbf{curriculum with two stages} (\cref{fig:method}).
In \emph{Stage~$1$}, \emph{teacher forcing} pairs geometrically corrected histories with absolute commanded targets, providing aligned supervision to reduce the base model's initial rotation deficit.
This works at first: three teacher-forced rounds lower rotation error from $11.99^\circ$ to $5.60^\circ$, but a fourth raises it to $6.93^\circ$.
Because corrected histories differ from those encountered during generation, we switch to \emph{Stage~$2$} when an update fails to improve camera control on held-out prompts, discarding that update and resuming from the last accepted checkpoint.
In this second stage, \emph{self forcing}~\cite{huang2025self} conditions on recorded histories generated by the model and uses targets defined relative to the poses it has reached, teaching the commanded motion from the states represented in those histories.
Finally, we match the warped targets' color statistics to their source frames and impose a selective floor on high-frequency energy to limit color changes and detail loss during recursive training.

On the held-out prompts with rotation, \texttt{WorldZero} lowers the mean error from $11.99^\circ$ to $4.13^\circ$ (\cref{tab:main}). It also lowers return orientation error from $12.73^\circ$ to $4.78^\circ$, significantly outperforms all six fine-tuning baselines on the same backbone, and records the lowest mean errors among evaluated models without 3D reconstruction at inference, while keeping imaging quality (VBench $0.7331$ vs.\ $0.7286$) and the base model's $84$\,s runtime per segment. The method contributes three elements.
\begin{itemize}
  \item[\ding{182}] \textbf{Supervision from the model's own rollouts.} We reproject generated views to target poses and use the regions supported by the warp as training targets.
  \item[\ding{183}] \textbf{A curriculum for camera control.} Absolute targets establish alignment along the commanded trajectory. Relative targets then teach the requested motion from poses reached in recorded rollouts.
  \item[\ding{184}] \textbf{Improved control at unchanged inference cost.} Geometry estimation and target construction are confined to training, so inference is unchanged from the base model.
\end{itemize}

%% file: sec/2_related_restructured.tex
\section{Related Work}
\label{sec:related}

\paragraph{Camera-Controllable Video Generation.}
Methods such as \texttt{MotionCtrl}~\cite{wang2024motionctrl}, \texttt{CameraCtrl}~\cite{he2025cameractrl}, and \texttt{AC3D}~\cite{bahmani2025ac3d} incorporate camera control into video diffusion models using videos paired with camera annotations, whose acquisition can be costly.
Interactive world models extend generation toward action-driven simulation~\cite{ha2018recurrent,bruce2024genie,valevski2025diffusion,alonso2024diffusion,zhang2025matrixgame}.
Within this setting, \texttt{UCM}~\cite{xu2026ucm} warps positional encodings with depth from \texttt{STream3R}~\cite{lan2026stream3r}, while \texttt{WorldWarp}~\cite{kong2025worldwarp} renders guidance from a \texttt{3DGS}~\cite{kerbl20233d} representation built using \texttt{TTT3R}~\cite{chen2026ttt3r}.
These approaches introduce explicit reconstruction during inference.
\texttt{Matrix-Game~2.0}~\cite{he2025matrix} instead conditions generation on control inputs, and \texttt{MemCam}~\cite{gao2026memcam} retrieves past views.
Memory retrieval also supports scene consistency in \texttt{WorldMem}~\cite{xiao2025worldmem}, \texttt{Context-as-Memory}~\cite{yu2025context}, and \texttt{VMem}~\cite{li2025vmem}, but retaining past observations does not by itself ensure accurate execution of camera commands.
\texttt{Warp-as-History}~\cite{wang2026warphistory} feeds reprojected observations into the model as visual context during generation. \texttt{WorldZero} instead uses reprojected views only as supervision during post-training.

\paragraph{Mitigating Exposure Bias in Generation.}
Conditioning on ground-truth histories during training can create a distribution mismatch when autoregressive models encounter their own predictions at inference.
\texttt{Scheduled Sampling}~\cite{bengio2015scheduled} gradually mixes observed and predicted histories, \texttt{DAgger}~\cite{ross2011reduction} collects supervision on states visited by the policy, and \texttt{Professor Forcing}~\cite{lamb2016professor} adversarially aligns dynamics under teacher forcing and free generation.
In video diffusion, \texttt{Self Forcing}~\cite{huang2025self} uses generated histories with a distribution-matching objective, extending the progression through \texttt{Diffusion Forcing}~\cite{chen2024diffusion} and \texttt{CausVid}~\cite{yin2025slow}.
\texttt{Reward Forcing}~\cite{lu2026reward} further weights training using motion rewards.
In autonomous driving, \texttt{CAT-K}~\cite{zhang2025closed} follows behavior cloning with supervised training on closed-loop rollouts guided by logged trajectories.
\texttt{WorldZero} applies a related progression to \emph{geometric execution}, using \emph{absolute teacher forcing} to establish alignment before switching to \emph{relative self forcing} on generated histories.
Both stages use geometrically corrected generated views, allowing the curriculum to address the history mismatch without logged target videos.

\paragraph{Self-Improvement and Alignment.}
Learning from model-generated rollouts, pseudo-labels, and reasoning traces supports iterative improvement in \texttt{AlphaGo Zero}~\cite{silver2017mastering}, \texttt{Noisy Student}~\cite{xie2020self}, \texttt{STaR}~\cite{zelikman2022star}, and \texttt{ReST}~\cite{gulcehre2023reinforced}.
Repeated training on unfiltered synthetic data can also degrade generative models~\cite{shumailov2024ai,alemohammad2024self}, motivating feedback that improves the training signal.
Video alignment uses preference optimization~\cite{rafailov2023direct,liu2025improving}, including geometry-based preferences in \texttt{VideoGPA}~\cite{du2026videogpa} and \texttt{Epipolar-DPO}~\cite{kupyn2025epipolar}, or differentiable rewards as in \texttt{VADER}~\cite{prabhudesai2024video}.
Other approaches reweight trajectories~\cite{peters2007reinforcement}, apply \texttt{DiffusionNFT}~\cite{zheng2026diffusionnft} through \texttt{WorldCompass}~\cite{wang2026worldcompass}, reward trajectory agreement~\cite{wang2026taming}, or align hidden geometric features~\cite{wu2026geometry}.
\texttt{SPIRAL}~\cite{yang2026spiral} combines planning and critic agents with generator updates driven by critic rewards after supervised initialization.
\texttt{WorldReward}~\cite{wang2026worldreward} uses preferences over generated clips to reward action adherence and visual quality during reinforcement learning.
\texttt{WorldZero} constructs \textbf{direct geometric supervision} by reprojecting each rollout toward the target poses. The resulting views specify appearance targets in the regions supported by reprojection.

%% file: sec/3_method_flow.tex
\section{Method}
\label{sec:method}

\subsection{Problem Setup and Motivation}
\label{sec:base}

We describe autoregressive video generation as a sequence of conditional transitions.
Each transition predicts a short block from the text prompt, camera commands, and visual history retained by the model.
Training must account for both the requested motion and the history used for each prediction.
The joint distribution makes these dependencies explicit:
\begin{equation}
  \begin{aligned}
    &p_\theta(z_{1:T}\mid c,P_{1:T}^{\mathrm{cmd}})\\
    &\qquad=\prod_{b=0}^{B-1}
      p_\theta(z_{\mathcal I_b}\mid c,C_b,P_{\mathcal I_b}^{\mathrm{cmd}}),
  \end{aligned}
  \label{eq:worldzero-factorization}
\end{equation}
where $\theta$ denotes the model parameters, $z_{1:T}$ the clean latent frames, $c$ the text prompt, and $P_{1:T}^{\mathrm{cmd}}$ the commanded poses in $\mathrm{SE}(3)$ relative to the initial frame.
For blocks of length $K$, $B=\lceil T/K\rceil$ and $\mathcal I_b=\{bK+1,\ldots,\min((b+1)K,T)\}$.
The context $C_b$ contains recent frames and frames retrieved by commanded pose~\cite{yu2025context}.
The base model's observed \emph{under-rotation} motivates training these conditional predictors with \textbf{geometrically corrected supervision}.

\subsection{\texttt{WorldZero}: Recursive Self-Improvement}
\label{sec:loop}

\texttt{WorldZero} alternates generation, geometric measurement, target synthesis, and fine-tuning (\cref{fig:method}). Each round begins with videos generated by the current checkpoint under camera trajectory prompts. Existing depth and pose estimators provide geometric measurements for constructing supervision. Each stage defines a target pose trajectory, evaluated as $P_i^\star$ at latent indices and $Q_j^\star$ at RGB timestamps.
Using a separate RGB index $j$, we reproject source frame $x_j$ with estimated pose $\widehat Q_j$ and depth $D_j$:
\begin{equation}
  (\widetilde x_j,M_j^{\mathrm{RGB}})
  =\mathcal W\!\left(x_j,D_j;\widehat Q_j\rightarrow Q_j^\star\right).
  \label{eq:worldzero-warp}
\end{equation}
The validity mask identifies regions supported by the source views.
The reprojected views and masks are mapped to the latent grid for supervision. These targets carry information that the rollouts lack: before each \emph{Stage~$1$} round, they are significantly closer to the commanded trajectory than the rollouts they are built from, by $6.13^\circ$, $4.55^\circ$, and $3.62^\circ$ in rounds $1$--3.

The \textbf{two-stage curriculum} couples the choice of history with the reference frame of supervision: \ding{182}~\emph{Stage~$1$ (teacher forcing)} uses corrected histories and absolute commanded targets to reduce the initial under-rotation. \ding{183}~\emph{Stage~$2$ (self forcing)} uses generated histories and block-relative targets to train on the states encountered by the model itself. After each round, a held-out camera-control comparison determines whether to retain the update. An accepted checkpoint starts the next round in the same stage. A rejected \emph{Stage~$1$} update triggers the switch to \emph{Stage~$2$} from the last accepted checkpoint. A rejected \emph{Stage~$2$} update ends training. In our run, a second \emph{Stage~$2$} round was rejected, so round~$4$ is the final model. This schedule follows curriculum learning from easier to harder settings~\cite{bengio2009curriculum}, with switching driven by learning progress~\cite{matiisen2020teacher}.

\label{sec:inference}
The final model keeps the base model's inference procedure. Geometric measurement and target synthesis are used only during training.

\subsection{Stage 1: Trajectory Alignment via Absolute Geometric Supervision}
\label{sec:stages}

\emph{Stage~1} addresses the initial trajectory discrepancy by aligning both the conditioning history and the supervision to the commanded path. This gives the model a consistent reference for learning the requested motion.

\paragraph{Geometric Trajectory Synthesis.}
To construct camera-aligned supervision from generated views, we project visible scene points into the commanded target camera.
Estimated depth lifts each source pixel into 3D, and the relative camera transformation determines its position in the target view.
This gives the mapping used by the warping operator:
\begin{equation}
  \lambda\bar u'
  =K_{\mathrm{int}}\bigl(
    R_{j\to\star}D_j(u)K_{\mathrm{int}}^{-1}\bar u
    +t_{j\to\star}\bigr),
  \label{eq:worldzero-reprojection}
\end{equation}
where $\bar u$ and $\bar u'$ are homogeneous source and target pixels, $K_{\mathrm{int}}$ is the calibrated intrinsic matrix, $D_j(u)$ is source depth along the optical axis, and $\lambda$ is target depth.
Writing the world-to-camera extrinsics of $\widehat Q_j$ and $Q_j^\star$ as $[R_j\mid t_j]$ and $[R_\star\mid t_\star]$ gives $R_{j\to\star}=R_\star R_j^\top$ and $t_{j\to\star}=t_\star-R_{j\to\star}t_j$.
The warp in \cref{eq:worldzero-warp} aggregates visible projections; $M_j^{\mathrm{RGB}}$ marks the supported regions used for supervision.

Applying this mapping to both histories and prediction targets places them on the same commanded trajectory:
\begin{equation}
  C_b=C_b^{\mathrm{corr}},\qquad P_i^\star=P_i^{\mathrm{cmd}},
  \label{eq:worldzero-stage1-data}
\end{equation}
where $C_b^{\mathrm{corr}}$ is the corrected latent history and $i\in\mathcal I_b$ indexes the target block.
We use a fixed turn speed in this stage to focus learning on the initial rotation deficit.

\paragraph{Frequency-Aware Optimization.}
\label{sec:training}
The backbone generates each block through four denoising passes. Camera rotation is settled in the first two passes: the predictions after passes $3$ and $4$ keep the rotation reached after pass $2$ (measured ratio $1.00$). To balance geometric correction with appearance preservation, we apply warped-view supervision to the first two passes and retain the starting model's predictions as a reference throughout denoising. The checkpoint at the beginning of each round is frozen as the teacher and evaluated on the same inputs as the student.

Let $\hat x_p$ and $t_p$ denote the student's and teacher's clean latent predictions at pass $p$. The early passes fit the warped targets at low frequencies through $\ell_p^{\mathrm{view}}$. The term $\ell_p^{\mathrm{detail}}$ transfers high-frequency information from the yaw-aligned teacher, while $\ell_p^{\mathrm{outside}}$ provides teacher supervision outside the valid warp region. The final two passes directly match the teacher's unaligned predictions. With $N$ latent elements per block, \emph{Stage~$1$} minimizes
\begin{equation}
  \begin{aligned}
    \mathcal L_{\mathrm{core}}
    =\frac{1}{4N}\Bigg[&\sum_{p=1}^{2}
      \bigl(\ell_p^{\mathrm{view}}+\ell_p^{\mathrm{detail}}
      +\ell_p^{\mathrm{outside}}\bigr)\\
      &+\sum_{p=3}^{4}\lVert\hat x_p-t_p\rVert_2^2\Bigg].
  \end{aligned}
  \label{eq:worldzero-core-loss}
\end{equation}

\subsection{Stage 2: Mitigating Exposure Bias via Relative Pose Conditioning}
\label{sec:switch}

Corrected histories provide coherent camera supervision in \emph{Stage~$1$}.
At inference, however, the model conditions on its own outputs, which may depart from those histories.
This mismatch is a form of \emph{exposure bias}~\cite{bengio2015scheduled} and motivates learning from the contexts encountered during generation. Teacher forcing also alters the pass-2 input: with the model's own history, the warped target plus fresh noise shifts the frozen teacher's clean-latent prediction by $19.7\%$ (relative) from the recorded one, versus $1.7\%$ with the recorded input.

\paragraph{Relative Pose Conditioned Alignment.}
\emph{Stage~2} constructs block training samples from the checkpoint's recorded rollouts and optimizes their average loss.
This replaces corrected histories with generated histories in the training objective:
\begin{equation}
  \widehat{\mathcal J}_{\mathrm{II}}^{(r)}(\theta)
  =\mathbb E_{s\sim\mathrm{Unif}(\mathcal D_{\mathrm{roll}}^{(r)})}
    \bigl[\mathcal L_{\mathrm{II}}(\theta;s,\theta^{(r)})\bigr],
  \label{eq:worldzero-empirical-objective}
\end{equation}
where $\mathcal D_{\mathrm{roll}}^{(r)}$ is the finite dataset for round $r$ and each sample $s$ contains a recorded history, commands, replay inputs, warped targets, and masks.
The checkpoint $\theta^{(r)}$ supplies both the rollouts and frozen teacher, and $\mathcal L_{\mathrm{II}}$ is the block loss defined in \cref{eq:worldzero-stage2-loss}.
The update thus learns from generated contexts while keeping the teacher and recorded data fixed within the round.

To make supervision compatible with these contexts, we anchor each target at the pose actually reached and apply the commanded motion from that boundary:
\begin{equation}
  \begin{aligned}
    C_b&=C_b^{\mathrm{roll}},\\
    P_i^\star&=\widehat P_{a_b}\oplus\Delta P_{a_b\to i}^{\mathrm{cmd}},
       \qquad i\in\mathcal I_b,\ b>0,
  \end{aligned}
  \label{eq:worldzero-stage2-data}
\end{equation}
where $C_b^{\mathrm{roll}}$ is the recorded latent history, $a_b$ is the boundary frame, and $\widehat P_{a_b}$ is its estimated pose.
Pose composition ($\oplus$) applies the commanded increment $\Delta P_{a_b\to i}^{\mathrm{cmd}}$ starting from the estimated boundary pose.
The initial block retains absolute targets.
This pairs each requested motion with the state represented in its conditioning history.
We refresh the recorded samples between rounds and use multiple turn speeds to supervise responses to different command magnitudes.

\paragraph{Preserving Color and High-Frequency Detail.}
\label{sec:color}
Teacher-forced rounds also erode color and early-pass detail: the colorfulness~\cite{hasler2003measuring} of evaluation videos falls from $0.197$ to $0.167$ over rounds $1$--3, as each warp desaturates frames by about $8\%$, and the pass-1 energy in the finest frequency band, relative to pass~$4$, falls from $0.985$ to $0.498$. To limit color changes, we match the mean and covariance of each warped target's low frequencies, within its valid mask, to those of its pre-warp source frame. With the masked low-frequency channel covariances $C_a$ of the target and $C_r$ of the source, the linear Monge--Kantorovich map~\cite{pitie2007linear}
\begin{equation}
  T=C_a^{-1/2}\bigl(C_a^{1/2}C_rC_a^{1/2}\bigr)^{1/2}C_a^{-1/2}
  \label{eq:worldzero-color}
\end{equation}
is applied to the centered low frequencies before the source mean and the target's high frequencies are restored.
Since regression with a mean squared error blurs predictions~\cite{mathieu2016deep} and frequency-domain losses help retain sharpness~\cite{jiang2021focal}, we also introduce a \textbf{frequency-aware energy constraint}, implemented as a selective detail floor on the first two passes.

\label{sec:floor}
Let $E_k(\cdot)$ measure energy in high-frequency band $k$, and let $c_p$ specify a minimum fraction of the teacher's final-pass energy. The additional loss and the full \emph{Stage~$2$} objective are
\begin{equation}
  \begin{aligned}
    \mathcal L_{\mathrm{floor}}
      &=\frac{1}{4N}\sum_{p=1}^{2}\sum_{i\in\mathcal I_b}\sum_k
        \bigl[c_pE_k(t_{4,i})-E_k(\hat x_{p,i})\bigr]_+,\\
    \mathcal L_{\mathrm{II}}
      &=\mathcal L_{\mathrm{core}}+\mathcal L_{\mathrm{floor}}.
  \end{aligned}
  \label{eq:worldzero-stage2-loss}
\end{equation}
With $[u]_+=\max(u,0)$, the constraint penalizes a prediction only when its band energy falls below the teacher-relative threshold. We set $c_1 = 0.30$ and $c_2 = 0.50$.

\newcommand{\WorldZeroRevisedImplementation}{%
\paragraph{Backbone and geometric estimators.}
We instantiate \texttt{WorldZero} with \texttt{minWM}~\cite{zhao2026minwm}, distilled from \texttt{Wan2.1-1.3B Action2V}~\cite{wan2025wan} using DMD~\cite{yin2024one}. \texttt{Depth Anything~3}~\cite{lin2026depth} supplies depth and camera poses, with yaw refined by homography registration and calibrated each round against \texttt{MapAnything}~\cite{keetha2026mapanything}.

\paragraph{Denoising inputs and targets.}
Each round generates and records its rollouts before fine-tuning. We construct latent target $y_1$ from the recorded first-pass clean prediction and $y_2$ from the final generated output, using reprojection followed by encoding into the backbone's latent space. Pass~$1$ reuses its generation noise in both stages. In \emph{Stage~$1$}, the pass-2 input is obtained by adding fresh noise to $y_2$ under the backbone's schedule. In \emph{Stage~$2$}, we replay the recorded pass-2 noisy input, $z_{b,2}=z_{b,2}^{\mathrm{roll}}$, together with the generated history. These recorded inputs remain fixed during the round's fine-tuning. The frozen teacher is the round's starting checkpoint and is evaluated on the same inputs as the student.

\paragraph{Training rollouts.}
Each round uses $100$ training prompts with two rollouts per prompt. The prompts specify long rotate-and-return, translate-and-return, or combined trajectories. The model generates $60$ latent frames per rollout, which decode to $237$ RGB frames at $832\times480$ and $16$\,fps. It uses denoising timesteps $1000$, $750$, $500$, and $250$ and attends to a $16$-frame context: the first frame, three frames retrieved by commanded pose, and the $12$ most recent frames. For the return leg, target construction borrows outbound views.

\emph{Stage~1} uses a fixed rotation speed of $3^\circ$ per step. \emph{Stage~2} assigns speeds of $1.5^\circ$, $2.0^\circ$, $2.5^\circ$, $3.0^\circ$, and $3.5^\circ$ per step, with about 20 prompts per speed. At the switch, we reuse the base prompts from the rejected \emph{Stage~1} round and regenerate the rollouts from the last accepted checkpoint.

\paragraph{Early-pass losses.}
For passes $1$ and $2$, the view term in \cref{eq:worldzero-core-loss} is $\ell_p^{\mathrm{view}}=\lVert M_p\odot G(M_p\odot(\hat{x}_p-y_p))\rVert_2^2$, where $M_p$ is the target's valid mask and $G$ is a spatial Gaussian low-pass filter with $\sigma=1$ latent pixel. Write $d_p=\hat{x}_p-\tilde t_p$ for the residual against the yaw-aligned teacher. The detail term sums $d_p^2-(Gd_p)^2$ on valid aligned elements, with elementwise squares. Outside $M_p$, $\ell_p^{\mathrm{outside}}$ adds $(Gd_p)^2$ where alignment is valid and uses $(\hat{x}_p-t_p)^2$ elsewhere.

We set $c_1=0.30$ and $c_2=0.50$ in \cref{eq:worldzero-stage2-loss}.
}

%% file: sec/4_experiments_restructured.tex
\section{Experiments}
\label{sec:experiments}

\subsection{Setup}
\label{sec:setup}

\paragraph{Implementation Details.}
We instantiate \texttt{WorldZero} with \texttt{minWM}~\cite{zhao2026minwm}, obtained by distilling \texttt{Wan2.1-1.3B Action2V}~\cite{wan2025wan} using \texttt{DMD}~\cite{yin2024one}.
For reprojection, \texttt{Depth Anything~3}~\cite{lin2026depth} provides depth and camera poses, with yaw refined by latent homography registration and calibrated each round against \texttt{MapAnything}~\cite{keetha2026mapanything}.
Each round uses $100$ training prompts and two random seeds per prompt, yielding $200$ generated segments.
Each rollout contains $60$ latent frames and decodes to $237$ RGB frames at $832\times480$ resolution and $16\,\mathrm{fps}$.
We train for $96$ optimization steps per round on eight \texttt{A800} GPUs with $80\,\mathrm{GB}$ memory each, using data parallelism and one sample per GPU for a total batch size of eight.
\begin{figure*}[t]
\centering
\includegraphics[width=\linewidth]{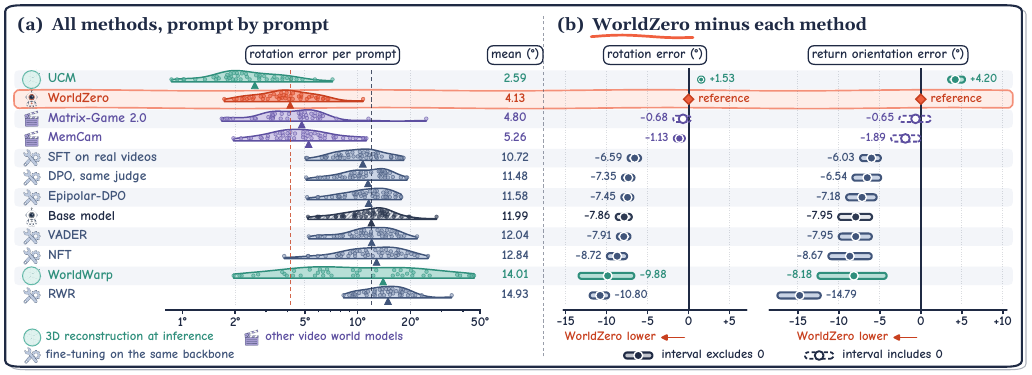}
\caption{\textbf{Prompt-by-prompt comparison with prior methods.} (a)~Rotation error on a log scale. Dots show individual prompts, triangles show model means, and dashed lines mark the means of the base model and \texttt{WorldZero}. (b)~Paired error differences computed as \texttt{WorldZero} minus each other method, with \(95\%\) bootstrap intervals. Negative values favor \texttt{WorldZero}, and filled markers indicate intervals that exclude zero.}
\label{fig:compare}
\end{figure*}

\paragraph{Evaluation.}
Our main evaluation uses $60$ held-out prompts: $19$ yaw-only, $25$ rotate-and-move, $8$ translation-only, and $8$ free-combination loops.
We estimate camera poses with \texttt{MapAnything}~\cite{keetha2026mapanything} and measure the angle between estimated and commanded orientations in degrees.
To avoid favoring any camera model, each method is measured with its own focal length, self-calibrated~\cite{hartley1994self} from pure rotation in its yaw-only videos.
\emph{Rotation error} averages this angle across frames on the 44 prompts with rotation (yaw-only and rotate-and-move), and \emph{return orientation error} measures it at the return point on the 52 prompts with a return leg.
We score imaging quality with VBench~\cite{huang2024vbench} on all $60$ segments.
We report paired differences with \(95\%\) bootstrap confidence intervals~\cite{efron1979bootstrap} and time generation per $237$-frame segment on one A800.

\paragraph{Baselines.}
We compare \texttt{WorldZero} with four external world models run from their official code and weights and with six fine-tuning baselines on the same backbone (\cref{tab:main}): supervised fine-tuning (SFT) on $209$ camera-annotated DL3DV clips~\cite{ling2024dl3dv}, DPO~\cite{rafailov2023direct} with our rotation error as the judge, \texttt{Epipolar-DPO}~\cite{kupyn2025epipolar}, \texttt{VADER}~\cite{prabhudesai2024video}, NFT~\cite{zheng2026diffusionnft} following \texttt{WorldCompass}~\cite{wang2026worldcompass}, and RWR~\cite{peters2007reinforcement}. All except SFT train on rollouts from a shared pool of $100$ training prompts.
All methods receive the same camera commands.
We equip all \texttt{minWM}-based models, including the base model, with the same pose-retrieved memory~\cite{yu2025context}.
\texttt{WorldZero} and the same-backbone baselines generate their first frame from text, while the external models use the base model's first frame as input.

\subsection{Quantitative Evaluation}
\label{sec:comparison}
\input{tab_main}
\begin{figure}[t]
\centering
\includegraphics[width=\linewidth]{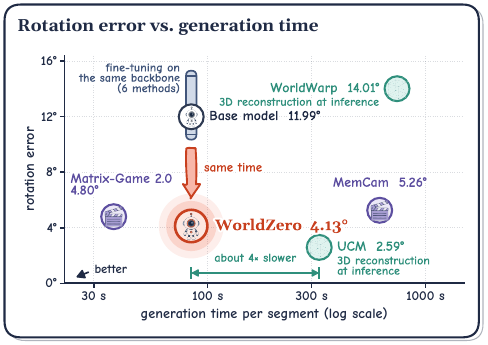}
\caption{\textbf{Rotation error vs.\ generation time.} Time is measured per $237$-frame segment on one A800 and shown on a log scale. The vertical bar at the base model's runtime spans the rotation errors of the six untimed same-backbone fine-tuning baselines.}
\label{fig:speed}
\end{figure}

\paragraph{Same-backbone fine-tuning baselines.}
\texttt{WorldZero} significantly outperforms all six evaluated fine-tuning baselines using the same backbone (\cref{tab:main,fig:compare}).
It reduces rotation error from $11.99^\circ$ to $4.13^\circ$ and return orientation error from $12.73^\circ$ to $4.78^\circ$.
The alternatives yield rotation errors between $10.7^\circ$ and $14.9^\circ$, with \texttt{RWR} increasing error relative to the base model.
\begin{figure*}[t]
\centering
\includegraphics[width=\linewidth]{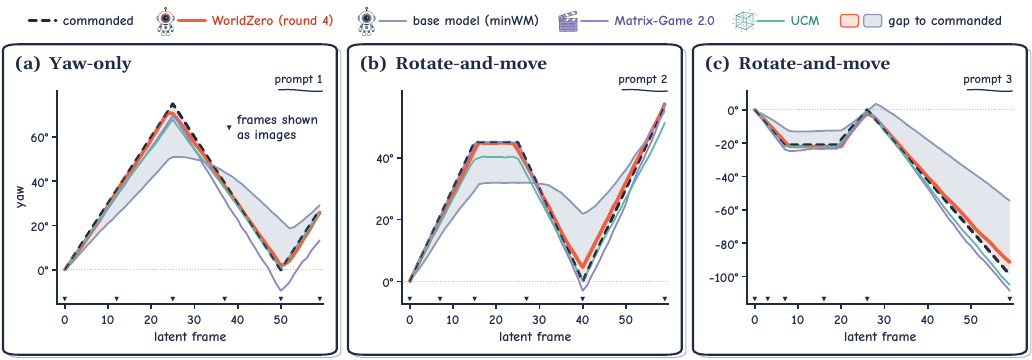}
\caption{\textbf{Commanded and measured yaw across three scenes.} \texttt{MapAnything} estimates frame-by-frame yaw for (a)~the fountain walkway from \cref{fig:qual}, (b)~the backyard deck, and (c)~the restaurant. The deck and restaurant sequences combine rotation and translation.}
\label{fig:yaw}
\end{figure*}
\begin{figure*}[t]
\centering
\includegraphics[width=1\linewidth]{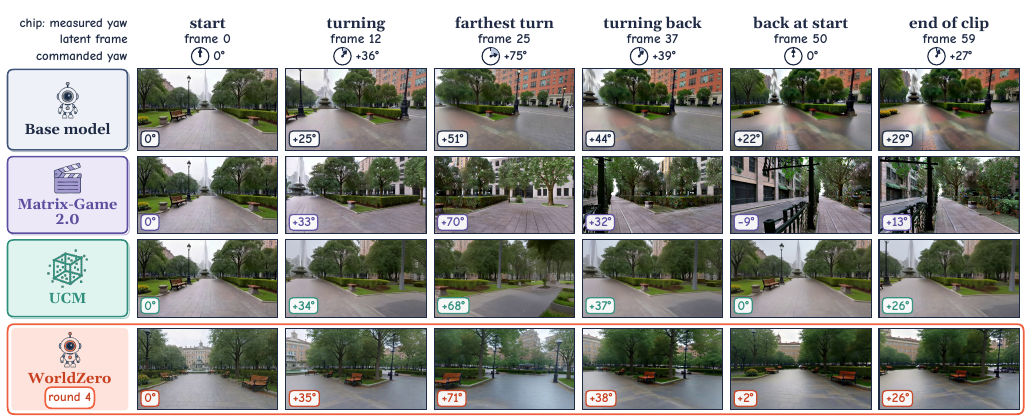}
\caption{\textbf{Turn and return on the fountain walkway.} The column headers give commanded yaw, and the labels on the frames give measured yaw. When the command returns to \(0^\circ\), the base model still faces \(22^\circ\) to the right, while \texttt{WorldZero} returns to \(2^\circ\) and recenters the walkway. \texttt{Matrix-Game~2.0} and \texttt{UCM} use the base model's first frame as input, and \texttt{WorldZero} generates its own from text.}
\label{fig:qual}
\end{figure*}

\paragraph{World models without 3D reconstruction at inference.}
\texttt{WorldZero} records the lowest mean rotation and return orientation errors in this group (\cref{tab:main}).
\texttt{Matrix-Game~2.0}, trained on large-scale videos with frame-level keyboard and mouse annotations, mostly from game engines~\cite{he2025matrix}, records $4.80^\circ$ and $5.43^\circ$, respectively; \texttt{WorldZero} adds no real or annotated video.
\texttt{WorldZero} is also significantly more accurate than \texttt{MemCam} in rotation ($-1.13^\circ$ [$-1.92$, $-0.34$]).

\paragraph{Methods with 3D reconstruction at inference.}
\texttt{UCM} achieves rotation and return orientation errors $1.53^\circ$ and $4.20^\circ$ lower than \texttt{WorldZero}, respectively, but takes $325\,\mathrm{s}$ per segment (\cref{tab:main,fig:speed}).
\texttt{WorldWarp} takes $740\,\mathrm{s}$ and has significantly higher errors on both metrics.
These comparisons position \texttt{WorldZero} between the two in accuracy while running faster than either.

\subsection{Qualitative Analysis}
\label{sec:qualitative}
\Cref{fig:yaw} compares commanded and measured yaw across three scenes. In the fountain sequence (\cref{fig:qual}), we also show how the change in yaw affects the framing. At the requested $75^\circ$ turn, \texttt{minWM} reaches $51^\circ$ and \texttt{WorldZero} reaches $71^\circ$. On the return command, \texttt{minWM} still faces $22^\circ$ to the right, while \texttt{WorldZero} faces $2^\circ$ and recenters the walkway.
\texttt{Matrix-Game~2.0} turns farther than \texttt{minWM} but returns to a view dominated by a tree and nearby facade. \texttt{UCM} returns to approximately $0^\circ$ and restores the initial framing closely.
The backyard and restaurant trajectories combine rotation and translation. In both, \texttt{WorldZero} follows the commanded yaw more closely than the base model at the marked large turns (\cref{fig:yaw}~(b) and (c)).
\begin{figure*}[t]
\centering
\includegraphics[width=\linewidth]{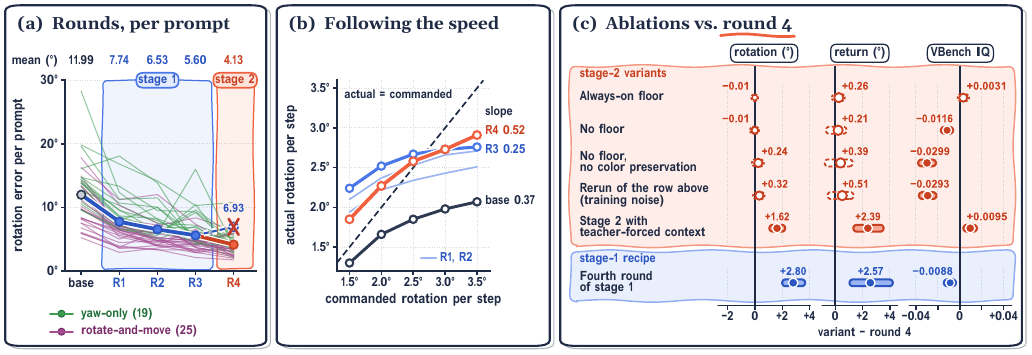}
\caption{\textbf{Round progression, speed following, and ablations.} (a)~Per-prompt and mean rotation error across training rounds, with the reverted fourth round of \emph{Stage~$1$} crossed out. (b)~Measured versus commanded rotation per step in the speed probe, where the diagonal \(y=x\) denotes exact speed following. (c)~Paired differences computed as each variant minus round~$4$, with \(95\%\) bootstrap intervals for rotation error, return orientation error, and VBench imaging quality.}
\label{fig:rounds}
\end{figure*}

\subsection{Ablation Studies}
\label{sec:ablation}

\paragraph{Progress across rounds.}
Each retained round significantly reduces rotation and return orientation errors relative to the base model (\cref{fig:rounds}~(a)).
Mean rotation error falls in each of the three teacher-forced rounds and drops by a further \(1.47^\circ\) after the switch to self forcing.
The final model is more accurate than the base model on every one of the $44$ rotating prompts, both yaw-only (\(14.37^\circ \to 4.74^\circ\)) and rotate-and-move (\(10.18^\circ \to 3.66^\circ\)).
The first two rounds also significantly improve VBench imaging quality over the base model, and rounds~$3$ and~$4$ stay close to it.

\paragraph{Stage switch and self-forced context.}
For the ablations in \cref{fig:rounds}~(c), we train each variant for one round from the round~$3$ checkpoint with identical hyperparameters.
A from-scratch rerun of one variant shifts rotation error by only \(+0.07^\circ\), indicating little training noise.
Continuing \emph{Stage~$1$} for a fourth round significantly increases rotation error from \(5.60^\circ\) to \(6.93^\circ\).
Compared with the full \emph{Stage~$2$} setup, the teacher-forcing variant scores higher on VBench and has rotation and return orientation errors that are \(1.62^\circ\) and \(2.39^\circ\) higher, respectively. The variant uses corrected histories, absolute targets, and the \emph{Stage~$1$} input and alignment settings, while keeping the other \emph{Stage~$2$} components. Relative to round~$3$, it barely changes rotation error (\(+0.15^\circ\)), so the rotation gain of \emph{Stage~$2$} requires the model's own histories.

\paragraph{Detail floor and color preservation.}
With color preservation held fixed, we compare the selective detail floor with an always-active floor and a variant without a floor (\cref{fig:rounds}~(c)).
Removing the selective floor lowers VBench imaging quality by \(0.0116\).
The always-active variant yields a slightly higher VBench score and a larger return orientation error than the selective variant.
Removing color preservation from the variant without a floor lowers VBench by about \(0.018\), while neither removal shows a clear effect on rotation error.

\paragraph{Multiple speed analysis.}
The speed probe (\cref{fig:rounds}~(b)) commands $1.5$--$3.5^\circ$ per step on eight further held-out yaw-only prompts and reads each step with a homography-based yaw reader ($99.5$--$99.8\%$ recovery on synthetic rotations). \emph{Stage~$1$} brings the measured rotation from \(1.98^\circ\) to \(2.73^\circ\) per step under the training command of \(3^\circ\) per step.
Across the tested speeds, however, the slope of measured versus commanded rotation falls from \(0.374\) in the base model to \(0.250\) in round~$3$, indicating a weaker response to changes in the command.
With five training speeds in \emph{Stage~$2$}, the slope rises to \(0.52\), and the final model scales its rotation more closely with the commanded speed.

%% file: tab_main.tex
\begin{table}[t]
\centering
\small
\setlength{\tabcolsep}{4pt}
\resizebox{\linewidth}{!}{%
\begin{tabular}{lccc}
\toprule
Method & Rot. err. & Return orient. err. & Time / segment \\
\midrule
\textbf{\texttt{WorldZero}} & $4.13$ & $4.78$ & $84$\,s \\
Base model (minWM) & $11.99^\dagger$ & $12.73^\dagger$ & $84$\,s \\
\midrule
Matrix-Game 2.0 & $4.80$ & $5.43$ & $37$\,s \\
MemCam & $5.26^\dagger$ & $6.67$ & $616$\,s \\
\midrule
\multicolumn{4}{l}{\textit{3D reconstruction at inference}} \\
UCM & $2.59^\ddagger$ & $0.58^\ddagger$ & $325$\,s \\
WorldWarp & $14.01^\dagger$ & $12.95^\dagger$ & $740$\,s \\
\midrule
SFT on real videos (same backbone) & $10.72^\dagger$ & $10.81^\dagger$ & $84$\,s$^*$ \\
DPO, same judge (same backbone) & $11.48^\dagger$ & $11.32^\dagger$ & $84$\,s$^*$ \\
Epipolar-DPO (same backbone) & $11.58^\dagger$ & $11.96^\dagger$ & $84$\,s$^*$ \\
VADER (same backbone) & $12.04^\dagger$ & $12.73^\dagger$ & $84$\,s$^*$ \\
NFT (same backbone) & $12.84^\dagger$ & $13.45^\dagger$ & $84$\,s$^*$ \\
RWR (same backbone) & $14.93^\dagger$ & $19.57^\dagger$ & $84$\,s$^*$ \\
\bottomrule
\end{tabular}}
\caption{Mean rotation and return orientation errors in degrees on $44$ and $52$ prompts, respectively, and generation time per segment of $237$ frames. $^\dagger$~\texttt{WorldZero} has significantly lower error. $^\ddagger$~The compared method has significantly lower error. A marker denotes a paired $95\%$ bootstrap interval that excludes zero (\cref{fig:compare}~(b)). $^*$~Runtime is inherited from the base model with the same architecture and four denoising passes.}
\label{tab:main}
\end{table}

%% file: sec/5_conclusion_limitations.tex
\section{Conclusion and Limitations}
\label{sec:conclusion}

\texttt{WorldZero} improves camera rotation tracking and return orientation by training on reprojected views from its own rollouts. Absolute targets establish alignment with the commanded trajectory, and relative targets teach the requested motion from the poses reached during generation. Geometry is used to build this supervision during post-training, and inference is unchanged from the base model. Autoregressive world models such as \texttt{minWM} under-rotate because their training labels overstate the motion in the footage, and correcting this with supervised learning would require costly camera-annotated video. \texttt{WorldZero} instead turns the model's own rollouts into geometric supervision. On 60 held-out prompts, it lowers mean rotation error from $11.99^\circ$ to $4.13^\circ$ and return orientation error from $12.73^\circ$ to $4.78^\circ$, outperforms all six fine-tuning baselines on the same backbone, and keeps VBench imaging quality ($0.7331$ vs.\ $0.7286$) and the $84\,\mathrm{s}$ runtime per segment. Three teacher-forced rounds reduce rotation error to $5.60^\circ$, and one self-forced round with relative targets brings it to $4.13^\circ$ while raising the slope of measured versus commanded rotation from $0.250$ to $0.52$.

\paragraph{Limitations.}
\label{sec:limitations}
\texttt{WorldZero} inherits the ambiguities of monocular geometric estimators.
In scenes dominated by moving objects, such as dense crowds, estimated camera poses may contain errors that affect the synthesis of supervision targets.
Extremely rapid rotational commands can reduce overlap with available source views, shrinking the valid reprojection mask and reducing the density of geometric supervision.
Future work will explore \emph{uncertainty-aware warping} and \emph{motion-robust estimators} for highly dynamic environments and longer exploration sequences.

%% file: sec/S_supp.tex
\setcounter{dbltopnumber}{4}
\renewcommand{\dbltopfraction}{0.85}
\raggedbottom
\section{More Implementation Details}
\label{app:impl}

This section completes the step-by-step specification of WorldZero in \cref{sec:method} (with evaluation protocols in \cref{app:eval}, quantitative tables in \cref{app:results}, and additional qualitative comparisons in \cref{app:qual}).

\paragraph{Geometric measurement.}
The focal length is the starting model's (the base model's for round~1); the Depth Anything~3 yaw calibration is estimated per starting model on dedicated calibration prompts rendered by that model.

\paragraph{Color preservation.}
Completing \cref{sec:color}, frame~0 and any frame whose valid warp mask covers less than $25\%$ of the frame are left unmodified.

\input{tab_ablation}
\input{tab_rounds}
\paragraph{Pre-training data checks.}
Before launching fine-tuning (see \cref{sec:loop}), each \emph{Stage~1} round checks that warped targets are significantly closer to the commanded trajectory than the generator's raw rollouts: the 95\% bootstrap lower bound on paired rotation-error reduction must exceed $0^\circ$ (measured gains were $6.13^\circ$ [$4.55$, $7.77$], $4.55^\circ$ [$3.51$, $5.58$], and $3.62^\circ$ [$2.91$, $4.38$] in rounds 1--3).

\paragraph{Training and optimization.}
For the earliest blocks of a segment that have fewer than 16 preceding context frames, available context frames are right-aligned and empty leading slots are masked out; blocks are reshuffled each epoch.
Each round uses AdamW~\cite{loshchilov2019decoupled} with learning rate $2\times10^{-6}$, $\beta = (0, 0.999)$, weight decay $0.01$, and gradient clipping at $10$, as in the base model's training.

\paragraph{Residual-yaw alignment.}
Following the notation of \cref{sec:training}, each frame receives a scalar residual yaw $\psi$, applied as a whole-frame rotation homography with nearest-neighbor sampling.
We select $\psi$ via a 1-D grid search minimizing $\lVert G(\tilde{t} - y)\rVert^2$ inside the mask, skipping candidate angles that leave fewer than half of the masked pixels valid.
The grid step is $\Delta\psi = 0.5 / \bigl(f (1 + u_{\max}^2)\bigr)$\,rad, where $f$ is the generator's focal length in latent pixels and $u_{\max} = (W/2)/f$ with latent width $W = 104$, bounding edge displacement to at most $0.5$ latent pixel ($\approx 0.28^\circ$) per step.
The search range is $|\psi| \le 0.5\times$ the frame's target-warping rotation angle in Stage~1 (and pass~2 of Stage~2), and $1.0\times$ plus one grid step in pass~1 of Stage~2.

\begin{figure}[t]
\centering
\includegraphics[width=\linewidth]{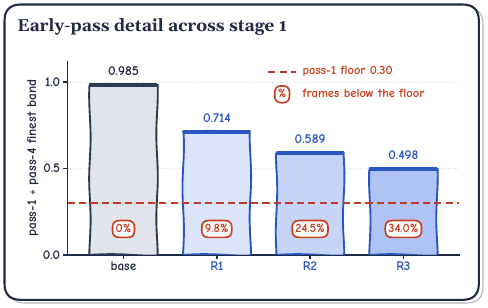}
\caption{\textbf{Early-pass detail across Stage~1} on 10 fixed training prompts: pass-1 finest-band energy relative to pass~4 on the training-loss scale (bars); dashed line: Stage~2 pass-1 floor $c = 0.30$; chips: percentage of frames falling below the floor.}
\label{fig:supp_detail}
\end{figure}

\paragraph{Detail floor.}
The three high-frequency bands in \cref{sec:floor} span $[0.1325, 0.2)$, $[0.2, 0.3)$, and $[0.3, \infty)$ cycles per latent pixel, computed via 2-D FFT after reflective padding; the hinge penalty adds to the loss numerator in \cref{sec:training} over the same denominator $N$.
\Cref{fig:supp_detail} motivates the use of a detail floor in Stage~2.
Dropping the floor lowers VBench by $0.0116$ [$0.0052$, $0.0182$] (\cref{tab:ablation}).

\paragraph{Denoising inputs and targets.}
Each round generates and records its rollouts before fine-tuning. We construct latent target $y_1$ from the recorded first-pass clean prediction and $y_2$ from the final generated output, using reprojection followed by encoding into the backbone's latent space. Pass~$1$ reuses its generation noise in both stages. In \emph{Stage~$1$}, the pass-2 input is obtained by adding fresh noise to $y_2$ under the backbone's schedule. In \emph{Stage~$2$}, we replay the recorded pass-2 noisy input, $z_{b,2}=z_{b,2}^{\mathrm{roll}}$, together with the generated history. These recorded inputs stay fixed during fine-tuning.

\paragraph{Training rollouts.}
The training prompts specify long rotate-and-return, translate-and-return, or combined trajectories. The model uses denoising timesteps $1000$, $750$, $500$, and $250$ and attends to a $16$-frame context: the first frame, three frames retrieved by commanded pose, and the $12$ most recent frames. Return-leg targets borrow outbound views.

\emph{Stage~1} uses a fixed rotation speed of $3^\circ$ per step. \emph{Stage~2} assigns speeds of $1.5^\circ$, $2.0^\circ$, $2.5^\circ$, $3.0^\circ$, and $3.5^\circ$ per step, with about 20 prompts per speed.

\paragraph{Early-pass losses.}
For passes $1$ and $2$, the view term in \cref{eq:worldzero-core-loss} is $\ell_p^{\mathrm{view}}=\lVert M_p\odot G(M_p\odot(\hat{x}_p-y_p))\rVert_2^2$, where $M_p$ is the target's valid mask and $G$ is a spatial Gaussian low-pass filter with $\sigma=1$ latent pixel. Write $d_p=\hat{x}_p-\tilde t_p$ for the residual against the yaw-aligned teacher. The detail term sums $d_p^2-(Gd_p)^2$ on valid aligned elements, with elementwise squares. Outside $M_p$, $\ell_p^{\mathrm{outside}}$ adds $(Gd_p)^2$ where alignment is valid and uses $(\hat{x}_p-t_p)^2$ elsewhere.

\section{More Evaluation Details}
\label{app:eval}

This section details the evaluation metrics, baseline training protocols, and ablation configurations used in \cref{sec:experiments}.

\paragraph{Evaluation prompts and reporting.}
The 60 held-out prompts are loops of 60 latent frames each.
MapAnything estimates camera poses at \(640\times352\) using self-calibrated focal lengths~\cite{hartley1994self}.
We compute paired bootstrap intervals from \(10{,}000\) resamples, pairing VBench scores by segment.
We time generation on a dedicated A800 after warm-up, excluding model loading.

\input{tab_pairs_main}
\begin{figure*}[t]
\centering
\includegraphics[width=\linewidth]{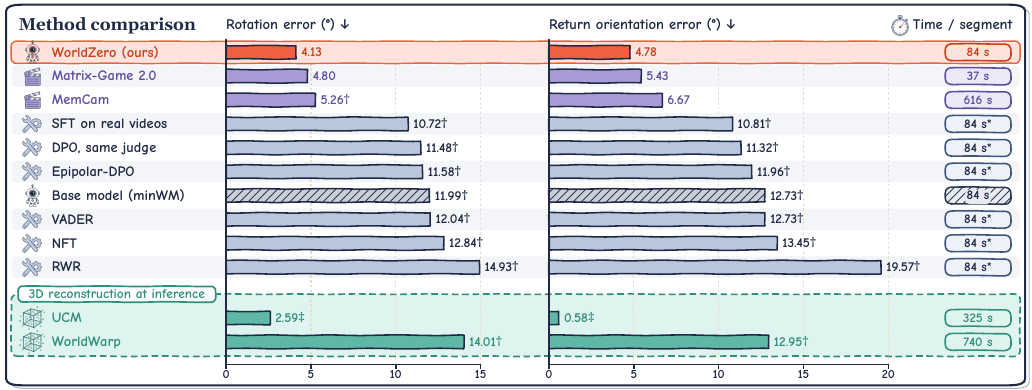}
\caption{\textbf{Full method leaderboard} corresponding to \cref{tab:main}. Bars show rotation error (44 prompts) and return orientation error (52 prompts) on a shared degree axis; right-hand chips show single-segment generation time on one A800. Methods are grouped into those requiring no 3D reconstruction at inference (top) and those running test-time 3D reconstruction (bottom teal box: UCM, WorldWarp), sorted by rotation error within each group. $^\dagger$~WorldZero is significantly more accurate; $^\ddagger$~significantly more accurate than WorldZero (95\% paired bootstrap interval excludes 0; \cref{tab:pairs_main}). $^*$~Runtime is inherited from the base model with the same architecture and four denoising passes.}
\label{fig:supp_leaderboard}
\end{figure*}

\paragraph{Image quality.}
VBench imaging quality follows the standard v0.1.5 protocol: full frames with the longer side resized to 512, scored with SPAQ-trained~\cite{fang2020perceptual} MUSIQ~\cite{ke2021musiq} weights.

\paragraph{Homography yaw reader for the multi-speed probe.}
The probe uses eight further held-out yaw-only prompts with two rollouts each.
The commanded speeds range from \(1.5^\circ\) to \(3.5^\circ\) per step in increments of \(0.5^\circ\).
The probe fits a pure vertical-axis rotation homography $B(x) \approx A(K R_y(\delta) K^{-1} x)$ between adjacent latent frames, with $K$ from each model's self-calibrated focal length.
Validated on spherical synthetic rotations of $1.5 / 2.0 / 2.5 / 3.0 / 3.5^\circ$ per step, it recovers $0.9977 / 0.9977 / 0.9947 / 0.9952 / 0.9973$ of true yaw.
Per-segment step size divides outbound yaw on rotating steps by step count; least-squares slopes across five speeds use 10,000 bootstrap resamples.

\paragraph{Same-backbone baseline protocols.}
The six comparisons on the same backbone are real-video SFT, same-judge DPO~\cite{rafailov2023direct}, Epipolar-DPO~\cite{kupyn2025epipolar}, VADER~\cite{prabhudesai2024video}, NFT~\cite{zheng2026diffusionnft}, and RWR~\cite{peters2007reinforcement}.
Supervised fine-tuning (SFT) trains on 209 camera-annotated real video clips from DL3DV~\cite{ling2024dl3dv}.
All self-generated baselines draw from a shared pool of 100 training prompts.
Both DPO baselines optimize the Flow-DPO objective~\cite{liu2025improving} on preference pairs formed from 4 base-model rollouts per prompt; same-judge DPO uses our geometric rotation error as the judge with $\beta = 500$, learning rate $2\times10^{-5}$, and LoRA~\cite{hu2022lora} ($\text{rank } 64, \alpha = 128$).
VADER and NFT generate rollouts online on the same 100 prompts; NFT follows WorldCompass~\cite{wang2026worldcompass} for 180 iterations with 2 groups of 16 rollouts per iteration, full-parameter AdamW (learning rate $10^{-5}$), $\beta = 1$, and no KL penalty.
RWR reweights the offline 4-rollout-per-prompt pool using the geometric judge's rotation reward via exponential advantage weighting $\exp(z/\beta)$ as in AWR~\cite{peng2019advantage}, where $z$ is the within-prompt reward z-score and $\beta = 1/2$ following Reward Forcing~\cite{lu2026reward}, for 300 steps.

\paragraph{Ablation configurations.}
The variants in \cref{tab:ablation} (\cref{fig:rounds}~(c)) differ from round~4 as follows:
\begin{itemize}
  \item \emph{Always-on floor:} applies the high-frequency penalty to all frames rather than clamping at the hinge floor.
  \item \emph{No floor:} removes the frequency floor term ($c = 0$).
  \item \emph{No floor, no color preservation:} removes both the detail floor and post-warp color preservation.
  \item \emph{Rerun of the row above:} repeats the preceding configuration from scratch to quantify end-to-end training variance.
  \item \emph{Stage~2 with teacher-forced context:} uses the Stage-1 settings for teacher forcing (target frames as context, absolute targets, target plus fresh noise as pass-2 input, and a $0.5\times$ pass-1 yaw-alignment bound) while keeping Stage~2's five speeds, color preservation, and selective detail floor.
  \item \emph{Fourth round of Stage~1:} runs the unmodified Stage-1 recipe (single $3^\circ$/step speed, absolute targets, no color preservation, teacher-forced context, no detail floor) on the same 100 base prompts as round~4.
\end{itemize}

\section{More Quantitative Results}
\label{app:results}

This section provides the numerical tables and confidence intervals underlying \cref{sec:comparison,sec:ablation}.

\paragraph{Round-by-round progression.}
\Cref{tab:rounds} pairs every round against the base model, giving the values plotted in \cref{fig:rounds}~(a).
Each retained round significantly reduces rotation and return orientation errors relative to the base model.
The stage-switch rule (\cref{sec:loop}) rejects a fourth Stage-1 round, which raises rotation error from $5.60^\circ$ to $6.93^\circ$ ($+1.33^\circ$ [$+0.76$, $+1.95$]), and launches Stage~2 from round~3; the resulting round~4 significantly improves rotation ($-1.47^\circ$ [$-2.30$, $-0.73$]) and return orientation error ($-1.61^\circ$ [$-2.63$, $-0.61$]) over round~3.

\paragraph{Ablation study.}
\Cref{tab:ablation} lists all metrics and paired 95\% bootstrap intervals against round~4 for the variants in \cref{fig:rounds}~(c) (defined in \cref{app:eval}).

\newpage
\paragraph{Comparison with prior methods.}
\Cref{fig:supp_leaderboard} visualizes rotation error, return orientation error, and runtime side by side for every method in \cref{tab:main}, and \cref{tab:pairs_main} reports the prompt-paired bootstrap intervals behind its significance markers.

\section{More Qualitative Results}
\label{app:qual}

\begin{figure*}[p]
\centering
\includegraphics[width=0.97\linewidth]{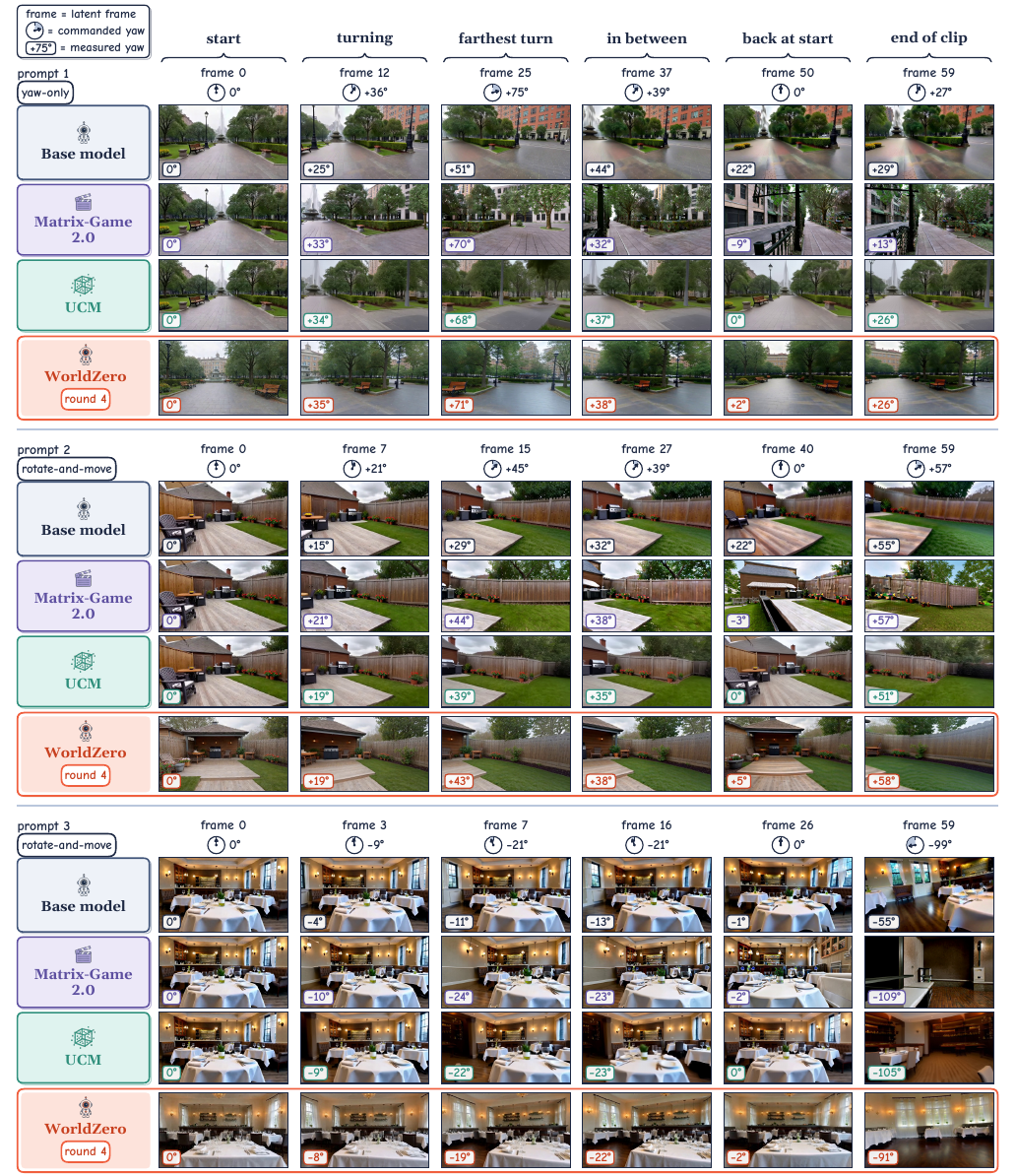}
\caption{\textbf{Examples on held-out prompts: comparison across methods} on the three scenes of \cref{fig:yaw} (city-park fountain walkway with benches, backyard wooden deck with patio furniture and grill, and restaurant dining room with white tablecloths and back bar) across start, turning, farthest turn, in between, back at start, and end of clip (bottom-left chips: measured yaw). WorldZero generates frame~0 from text. Matrix-Game~2.0 and UCM start from the base model's frame~0.}
\label{fig:qual_supp_compare}
\end{figure*}

\Cref{fig:qual_supp_compare} shows the three held-out prompts of \cref{fig:yaw}.
WorldZero's measured yaw tracks the command: on the fountain walkway it reaches $+71^\circ$ at the $+75^\circ$ turn and $+2^\circ$ when the command returns to $0^\circ$, while the base model reaches $+51^\circ$ and still faces $+22^\circ$.
Matrix-Game~2.0 follows the turns but comes back to a different place there.

%% file: tab_ablation.tex
\begin{table*}[t]
\centering
\small
\setlength{\tabcolsep}{4pt}
\resizebox{\textwidth}{!}{%
\begin{tabular}{lcccccc}
\toprule
Variant & Rot. err. & Return orient. err. & VBench IQ & $\Delta$ rot. vs round 4 & $\Delta$ return orient. vs round 4 & $\Delta$ VBench vs round 4 \\
\midrule
\textbf{Round 4 (final)} & 4.13 & 4.78 & 0.7331 & -- & -- & -- \\
Always-on floor & 4.12 & 5.04 & 0.7362 & $-$0.01 [$-$0.33, $+$0.29] & $+$0.26 [$-$0.31, $+$0.77] & $+$0.0031 [$-$0.0027, $+$0.0091] \\
No floor & 4.12 & 4.99 & 0.7215 & $-$0.01 [$-$0.43, $+$0.36] & $+$0.21 [$-$0.75, $+$0.90] & $-$0.0116 [$-$0.0182, $-$0.0052] \\
No floor, no color preservation & 4.37 & 5.17 & 0.7032 & $+$0.24 [$-$0.28, $+$0.71] & $+$0.39 [$-$0.84, $+$1.35] & $-$0.0299 [$-$0.0389, $-$0.0209] \\
Rerun of the row above (training noise) & 4.44 & 5.29 & 0.7038 & $+$0.32 [$-$0.20, $+$0.77] & $+$0.51 [$-$0.63, $+$1.41] & $-$0.0293 [$-$0.0382, $-$0.0204] \\
Stage 2 with teacher-forced context & 5.74 & 7.17 & 0.7426 & $+$1.62 [$+$0.98, $+$2.29] & $+$2.39 [$+$1.25, $+$3.62] & $+$0.0095 [$+$0.0023, $+$0.0165] \\
Fourth round of Stage~1 & 6.93 & 7.35 & 0.7243 & $+$2.80 [$+$1.92, $+$3.75] & $+$2.57 [$+$0.97, $+$4.29] & $-$0.0088 [$-$0.0155, $-$0.0026] \\
\bottomrule
\end{tabular}}
\caption{Ablations. Variants train one round from round 3 with the same steps, batch, learning rate and teacher, paired against round 4.}
\label{tab:ablation}
\end{table*}

%% file: tab_rounds.tex
\begin{table*}[t]
\centering
\small
\setlength{\tabcolsep}{4pt}
\resizebox{\textwidth}{!}{%
\begin{tabular}{lcccccc}
\toprule
Model & Rot. err. & Return orient. err. & VBench IQ & $\Delta$ rot. vs base & $\Delta$ return orient. vs base & $\Delta$ VBench vs base \\
\midrule
Base model & 11.99 & 12.73 & 0.7286 & -- & -- & -- \\
Round 1 (Stage~1) & 7.74 & 8.82 & 0.7434 & $-$4.25 [$-$5.09, $-$3.50] & $-$3.91 [$-$5.42, $-$2.47] & $+$0.0148 [$+$0.0097, $+$0.0200] \\
Round 2 (Stage~1) & 6.53 & 8.53 & 0.7411 & $-$5.46 [$-$6.53, $-$4.54] & $-$4.20 [$-$5.88, $-$2.64] & $+$0.0125 [$+$0.0058, $+$0.0192] \\
Round 3 (Stage~1) & 5.60 & 6.39 & 0.7281 & $-$6.39 [$-$7.85, $-$5.04] & $-$6.34 [$-$8.68, $-$4.14] & $-$0.0006 [$-$0.0094, $+$0.0084] \\
\textbf{Round 4 (Stage~2, final)} & 4.13 & 4.78 & 0.7331 & $-$7.86 [$-$9.02, $-$6.81] & $-$7.95 [$-$10.21, $-$5.83] & $+$0.0044 [$-$0.0036, $+$0.0123] \\
\bottomrule
\end{tabular}}
\caption{Each round paired against the base model (60 held-out prompts; rotation 44, return orientation 52, VBench 60 segments).}
\label{tab:rounds}
\end{table*}

%% file: tab_pairs_main.tex
\begin{table*}[t]
\centering
\footnotesize
\setlength{\tabcolsep}{4pt}
\begin{tabular}{lcc}
\toprule
Comparison & Rot. err. & Return orient. err. \\
\midrule
$-$ Base model & $-$7.86 [$-$9.02, $-$6.81] & $-$7.95 [$-$10.21, $-$5.83] \\
$-$ Matrix-Game 2.0 & $-$0.68 [$-$1.98, $+$0.39] & $-$0.65 [$-$2.74, $+$1.32] \\
$-$ MemCam & $-$1.13 [$-$1.92, $-$0.34] & $-$1.89 [$-$3.74, $+$0.09] \\
$-$ UCM & $+$1.53 [$+$1.04, $+$2.04] & $+$4.20 [$+$3.21, $+$5.51] \\
$-$ WorldWarp & $-$9.88 [$-$13.56, $-$6.50] & $-$8.18 [$-$12.74, $-$4.05] \\
$-$ SFT on real videos & $-$6.59 [$-$7.57, $-$5.68] & $-$6.03 [$-$7.54, $-$4.76] \\
$-$ DPO, same judge & $-$7.35 [$-$8.26, $-$6.48] & $-$6.54 [$-$8.48, $-$4.72] \\
$-$ Epipolar-DPO & $-$7.45 [$-$8.34, $-$6.62] & $-$7.18 [$-$9.24, $-$5.27] \\
$-$ VADER & $-$7.91 [$-$8.88, $-$6.97] & $-$7.95 [$-$10.15, $-$5.86] \\
$-$ NFT & $-$8.72 [$-$10.10, $-$7.38] & $-$8.67 [$-$11.41, $-$5.87] \\
$-$ RWR & $-$10.80 [$-$12.20, $-$9.57] & $-$14.79 [$-$17.63, $-$12.09] \\
\bottomrule
\end{tabular}
\caption{Paired intervals for Table~\ref{tab:main} (round 4 $-$ method; rotation 44 prompts, return orientation 52).}
\label{tab:pairs_main}
\end{table*}